%% file: main.tex
\documentclass[runningheads,orivec]{llncs}
\usepackage[T1]{fontenc}
\usepackage{newtxtext} %
\usepackage[varvw]{newtxmath} 
\usepackage{graphicx}
\usepackage[all,british]{foreign}
\usepackage{booktabs}
\usepackage{multirow, multicol}
\usepackage{tabularx}
\usepackage[capitalise]{cleveref}
\usepackage{siunitx}
\usepackage[caption=false]{subfig}

\begin{document}
\title{Prior Learning for Variational Human Pose Generation}
\author{Cuong Le \and Ioannis Athanasiadis \and Pavlo Melnyk \and Mårten Wadenbäck}
\authorrunning{C. Le et al.}
\institute{Linköping University, Sweden \\
\email{\{firstname.lastname\}@liu.se}
}

\maketitle              
%
\input{sections/0_abstract}
\input{sections/1_introduction}
\input{sections/2_related_work}
\input{sections/3_methodology}
\input{sections/4_experiments}

\input{sections/5_conclusion}
\footnotesize
\bibliographystyle{splncs04}
\bibliography{references}
%

\end{document}

%% file: sections/0_abstract.tex
\begin{abstract}
Human motion capture remain a challenge in computer vision due to the complexity of the human body.
The body articulation propagates errors between joints and causes implausible poses when encountering occlusions or scene ambiguity.
Prior work make use of a prior distribution of valid human poses to constrain the search range of the motion captures, \eg the standard VPoser with a vanilla variational autoencoder (VAE) architecture.
However, the single-modal Gaussian prior in the vanilla VAE is unsuited for the complex human pose distribution, potentially leading to a smoothing effect where the model is encouraged to generate the population-average poses during inference.
On the contrary, the distribution of natural human poses is inherently multi-modal, with multiple modes correspond to different types of pose, and the prior should be modeled as such.
To this end, we propose the learning of multi-modal latent prior for the VAE, specifically as Mixtures of Gaussian with learnable parameters, to better capture the complexity of the human pose prior distribution.
The experiment results show clear advantages of multi-modal prior to single-modal on the large-scale human dataset AMASS, with major improvements on generative and accuracy metrics such as Recall, Precision, FID and reconstruction errors.
We further demonstrate the benefit of the learned multi-modal prior on the downstream task of SMPL mesh fitting on the popular Human3.6M dataset, using the 2D human keypoints estimated from monocular view by an off-the-shelf 2D estimator.
The 3D poses recovered via our model achieve the highest accuracy, with the improvement in MPJPE-PA up to $15.8\%$ to the closest performing model.
\keywords{Variational human pose \and Prior learning \and Generative model.}
\end{abstract}

%% file: sections/1_introduction.tex
\section{Introduction}
\label{sec:introduction}

The generation of plausible human poses plays a crucial role in multiple research on 3D humans such as mesh recovery, motion synthesis, and trajectory refinement.
Traditional keypoint-based 3D pose estimation approaches~\cite{le_tmlr2026_fmpose} consider only the kinematics accuracy and often bypass other aspects of the human body, \eg shape, volume, or deformation.
Modern approaches use the parameterized SMPL model~\cite{loper_acm15_smpl}, and its variations~\cite{pavlakos_cvpr19_smplx}, to address the shortcomings of the keypoint-based approaches.
Instead of estimating the 3D keypoint coordinates, SMPL-based approaches estimate the body-joint rotations (often as axis-angles) and a shape parameter to control/modify a neutral body pose to match the observations~\cite{bogo_eccv16_keepsmpl}.
However, SMPL-based approaches have multiple challenges: 1) the SMPL human model is an articulated system, \ie rotations of parent-joints affect child-joints, and thus errors propagate along the kinematic chain; and 2) the observations are often low-dimensional, \eg $17$ keypoints in Human3.6M~\cite{ionescu_pami_h36m}, or $16$ in COCO~\cite{jin_eccv20_cocopose} skeletons, making the fitting of the high-dimensional SMPL model (up to $6\,890$ vertices) ill-posed, and likely result in implausible artifacts such as twisting.

To address the challenges of SMPL-based approaches, prior work makes use of a prior distribution over valid human poses, often obtained from large-scale databases such as AMASS~\cite{mahmood_iccv19_amass}.
The standard approach from~\cite{pavlakos_cvpr19_smplx}, namely VPoser, learn the mapping from the standard Gaussian distribution to the SMPL body pose distribution via a variational autoencoder (VAE).
In a similar fashion, recent approaches leverage modern generative models to better learn the mapping, \eg normalizing flows~\cite{he_cvpr24_nrdf}, or diffusion models~\cite{lu_iccv25_dposerx}.
Using AMASS dataset, the model is trained to reconstruct the SMPL body poses from a latent $32$-dimensional vector, constrained to belong to the standard Gaussian distribution.
By using VPoser, the motion capture applications avoid directly modifying the highly unconstrained SMPL body poses that can produce implausible humans, but instead optimize on the latent vector that guarantees to produce plausible poses via the VAE decoder.
The standard Gaussian distribution prior used in VPoser is single-modal, \ie a single zero mean and identity variance for the latent vector. 
However, it is not suitable for the complex natural human pose distribution, since the distribution of valid natural human poses is inherently multi-modal, with multiple modes corresponding to different pose types.
Using a single-modal prior thus leads to a smoothing effect where the VAE decoder is encouraged to produce a population-average body pose, deteriorating the capability of the optimization process on the latent vector.

To this end, we propose learning the multi-modal prior distribution with learnable parameters to better capture the complexity in the natural human pose distribution.
Specifically, we implement the prior distribution of the VAE's latent vector as a Mixture of Gaussians (MoG), with learnable means and variances for each Gaussian component.
Unlike a standard single-modal prior that compresses all possible SMPL body poses into one single mode at zero, the MoG prior learns to separate the pose distribution into multiple categories with respect to different modes.
The experiments are conducted on the AMASS dataset~\cite{mahmood_iccv19_amass}, where the VAE is trained to reconstruct the pose, and the latent vector is regularized towards the learnable multi-modal MoG distribution via the Kullback–Leibler (KL) divergence loss~\cite{athanasiadis_tmlr25_priorlearn}.
Experiment results show improvements of the multi-modal prior over the single-modal prior in reconstruction errors on both SMPL mesh and 3D joints, as well as on multiple generative metrics such as Recall, Precision, Coverage, Density, and FID.
We further demonstrate the benefit of multi-modal prior on the challenging task of 3D mesh fitting to 2D poses on the Human3.6M dataset~\cite{ionescu_pami_h36m}.

In summary, our contributions are listed as follows:
\begin{itemize}
    \item We place the single-modal standard Gaussian prior of VPoser with the learnable multi-modal MoG prior with higher capacity for archiving the complex highly dimensional distribution of natural human body pose.
    \item We investigate different numbers of MoG components and the corresponding pose type from each component, which prevents the smoothing effect of the VAE's incentive to predict population-average poses with close-to-zero-mean latents.
    \item We demonstrate the use of a multi-modal prior for the task of SMPL mesh fitting to 3D keypoints via optimization on the latent vector of the VAE, achieving higher recovered 3D pose accuracy from 2D inputs.
\end{itemize}

%% file: sections/2_related_work.tex
\section{Related work}
\label{sec:related_work}

\subsection{Human body representation}
\label{subsec:related_body}

The 3D human captures is a major problem in computer vision and robotics.
Earlier work represent the human with kinematics-only 2D/3D keypoints, or dynamics-based simulated humanoid proxies~\cite{le_tmlr2026_fmpose,le_nip24_osdcap}.
Early representations mostly focus on recovering the body kinematics, and often overlook the more fine-grained details about the human body such as volume and shape deformation.
The work from~\cite{loper_acm15_smpl} addresses these issues via a parametric model SMPL constructed from large-scale body scan database.
The SMPL's shape and pose are respectively controlled by a set of PCA coefficients and 3D joint rotations.
Other variants such as the SMPL-X~\cite{pavlakos_cvpr19_smplx} provides additional parameters for the hand, finger pose and facial expressions.
In this work, we only consider the validity of the SMPL poses, specifically address the challenge of generating plausible pose from random noise.

\subsection{Prior learning }
\label{subsec:related_learning}
The prior plays a dual role in VAEs, as it realizes both the source distribution used for novel sample generation and the target of the variational posterior.
The shortcoming of assuming an overly simplistic prior has been heavily discussed in the literature~\cite{lin2020ladder,tomczak2018vae}.
In particular, choosing an unsuitable prior can often lead to unconstrained generation when high-density regions in the prior are assigned low density by the aggregated posterior (\ie, the prior hole problem~\cite{aneja2021contrastive}).
Additionally, an ill-fitting prior can over-regularize the posterior towards a distribution that does not account for the nature of the data~\cite{tomczak2018vae}, hindering the encoder's ability to capture relevant semantic structure~\cite{goyal2017nonparametric}.
A common approach to alleviate these issues is modeling the prior as a mixture of Gaussians and learning it alongside the variational posterior~\cite{athanasiadis_tmlr25_priorlearn,tomczak2018vae}.
Naturally, this construction enjoys application in scenarios where inferring the cluster structure is of relevance~\cite{liudual}.
Kalatzis et al.~\cite{kalatzis2020variational} take another perspective on prior learning, questioning the core assumption of the Euclidean latent space in VAEs and replacing the standard Gaussian with a Brownian motion prior that is inferred from the data.

\subsection{Human pose prior}
\label{subsec:related_prior}

The SMPL model is over-parameterized, \ie a mesh with $6890$ vertices is controlled by only $10$-dimensional shape vector and $23\times3$ joint rotations.
This means not all shapes and joint rotations could produce plausible SMPL pose, with common issues including joint twisting and poses that heavily violate human limitation.
This challenge leads to a need for a prior on valid poses.
The early work~\cite{bogo_eccv16_keepsmpl} train a Gaussian mixture model (GMM) on the sub 1M motion capture data, but fitting an GMM directly on the 3D rotation data (axis-angle) is challenging and results in low capacity.
VPoser~\cite{pavlakos_cvpr19_smplx} instead learns this highly non-linear mapping via an variational autoencoder (VAE), while constraining the low-dimensional latent vector to be from the standard Gaussian distribution.
The mean-centered nature of the standard Gaussian distribution is however unsuited for human pose data, since it compresses all possible poses to a single mode near origin and poorly represents data that is far away.
GAN-S~\cite{davydov_cvpr22_gans} addresses this smoothing effect using the generative adversarial training of GAN models.
Despite that the latent encoding from GAN-S is more separated than VPoser, GAN-S requires a bounded spherical prior of 3D rotations, which is non-linear and difficult to be used as regularization when optimizing the latent towards downstream tasks.
Recent approaches leverage modern generative models to better capture the mapping from the Gaussian distribution to 3D-pose data distribution, \eg  
NRDF~\cite{he_cvpr24_nrdf} with the Riemannian flow matching, or DPoser-X~\cite{lu_iccv25_dposerx} with the diffusion model.
While modern generative models excel at approximating the generative mapping, they mainly operate directly on the human pose, \ie they map a random highly-implausible initial pose and to a valid human pose, which does not ensure the pose plausibility when optimizing the pose toward different tasks.
Meanwhile, VPoser or GAN-S provide a well-behave compact latent vector for direct optimization, thus these remain the standard approaches for 3D human pose recovery.
In this work, we investigate the learning of VPoser's prior as Mixture of Gaussian, addressing the oversmoothing effect of the standard uni-modal Gaussian prior.

%% file: sections/3_methodology.tex
\section{Methodology}
\label{sec:method}

\begin{figure}[t]
    \centering
    \includegraphics[width=\linewidth]{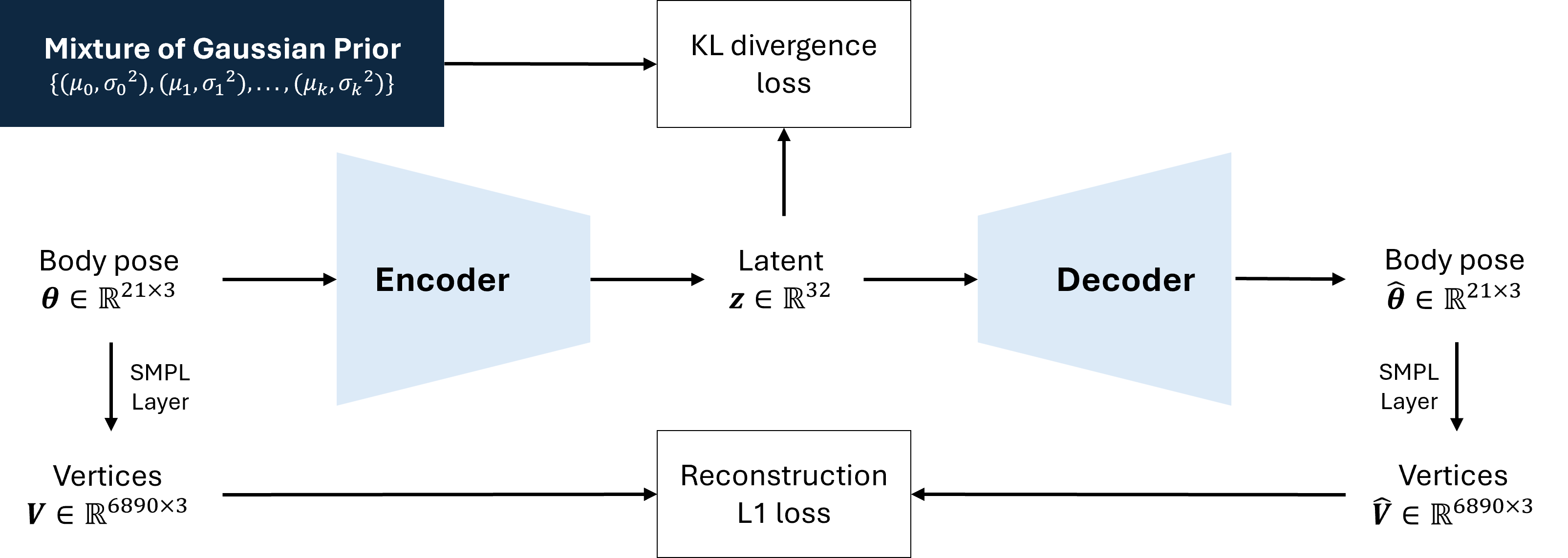}
    \caption{
    An overview of the proposed VAE architecture with a learnable MoG prior.
    The VAE encodes the pose $\theta$ into a latent $\mathbf{z}$ and decodes back to the predicted pose $\hat{\theta}$.
    The input and reconstructed meshes $\mathbf{V}$ and $\hat{\mathbf{V}}$ are obtained via the SMPL Layer.
    The VAE learns to minimize the L1 loss between the two meshes, while being regularized to follow the MoG prior via the KL divergence loss.
    }
    \label{fig:overview}
\end{figure}

\subsection{Preliminaries}
\label{subsec:preliminaries}

We use the human volumetric model SMPL~\cite{loper_acm15_smpl} parameterized by: 1) a 3D body pose $\theta\in\mathbb{R}^{J\times3}$ where $J$ is the number of joints, 2) a shape $\beta\in\mathbb{R}^{10}$, 3) a body orientation $\Theta\in\mathbb{R}^{3}$, and 4) a body translation $\tau\in\mathbb{R}^{3}$.
These variables rotate, translate, and deform the SMPL mesh $\mathcal{V}\in\mathbb{R}^{V\times3}$, where $V$ is the number of vertices, to fulfill reconstruction objectives.
The learning of a plausible generative prior is only applied to the body pose $\theta$ via the large-scale dataset AMASS~\cite{mahmood_iccv19_amass}.
The global translation $\tau$ and orientation $\Theta$ are directly tied to the input camera pose, and thus they are recovered separately depending on the task and do not require prior learning.

We train a variational autoencoder to learn the latent representation of human pose, and enforce the latent distribution to be a learnable Mixture of Gaussians.
The overview of the proposed approach is given in~\cref{fig:overview}.
At training, the VAE receives the body pose $\theta$, encodes the body pose to the latent $\mathbf{z}\in\mathbb{R}^{32}$, and learns to decode the latent back to body pose $\hat{\theta}$.
The input and reconstructed body meshes $\mathbf{V}$ and $\hat{\mathbf{V}}$ are obtained via the linear blend skinning process of~\cite{loper_acm15_smpl}, denoted as SMPL Layer.

\subsection{Prior learning}
\label{subsec:prior_learning}

Given the prior $p_{\mathbf{z}}$ on the latent space, the encoder $q_\phi(\mathbf{z}|\theta)$ that approximates the posterior and the decoder $p_\psi(\theta|\mathbf{z})$, parameterized by $\phi$ and $\psi$ respectively, we evaluate the ELBO, denoted as $W$, at body pose $\theta$ as:
\begin{equation}
    W(\theta;q_\phi,p_\psi) = -\alpha~\textup{KL}\left(q_\phi(\mathbf{z}|\theta)||p_{\mathbf{z}}\right) + \mathbb{E}_{\mathbf{z}\sim q_{\mathbf{z}|\theta}} \left(\log p_\psi(x|\mathbf{z})\right)~,
    \label{eq:elbo}
\end{equation}
where $\textup{KL}\left(\cdot||\cdot\right)$ is the Kullback–Leibler divergence, $\phi$ and $\psi$ are parameterized by neural networks, and $\alpha$ is a hyperparameter that weights the contribution of the KL term. Following~\cite{tomczak_gen24}, the evidence lower bound (ELBO) can be reformulated as: 
\begin{equation}
    \mathbb{E}_{\theta}\left(W(\theta);q_\phi,p_\psi\right) = \mathbb{E}_{\theta} \left(\mathbb{E}_\mathbf{z}\left(\log p_\psi(\theta|\mathbf{z})\right)\right) + \alpha\left[\mathbb{H}\left(q_{\phi(\mathbf{z}|\theta)} - \textup{CE}(q_\phi(\mathbf{z})||p_\mathbf{z}(\mathbf{z}))\right)\right]~,
    \label{eq:elbo_max}
\end{equation}
where $\mathbb{H}(\cdot)$ and $\textup{CE}(\cdot||\cdot)$ are the Shannon and cross entropies, respectively. The reformulation above reveals that the optimal prior can be found as the maximizer of the ELBO as $p^*_\mathbf{z}=q_\phi(\mathbf{z})$, when the $-\textup{CE}$ is maximized, thus utilizing a \emph{trainable MoG prior} is a better alternative to the standard Gaussian.
Instead of the uni-modal normal distribution, we construct the multi-modal MoG prior with the corresponding density function:
\begin{equation}
    p_{\textup{MoG}} = \sum_{k=1}^K w_k \mathcal{N}(x|\mu_k,\sigma_k^2\mathbf{I})~,
    \label{eq:mog_density}
\end{equation}
where $K$ is the number of components, $w_k$ is the non-negative weight that sum to 1 ($\sum_{k=1}^{K}\pi_k=1$) representing the probability of sampling from mode $k$, $\mu_k$ and $\sigma_k^2\mathbf{I}$ are the mean and covariance of the component $k$.
We set the $\mu_k$ and $\sigma_k$ to be learnable parameters when training the VAE, while fixing the weight $w_k$ to be uniform.

\subsubsection{Training objectives}
The VAE is trained with the following loss function:
\begin{equation}
    \mathcal{L} = \lambda_{\textup{m}}\mathcal{L}_{\textup{mesh}} + \lambda_{\textup{j}}\mathcal{L}_{\textup{kps}} + \lambda_{\textup{p}}\mathcal{L}_{\textup{pose}} + \lambda_{\mathrm{KL}}\mathcal{L}_{\mathrm{KL}}~,
    \label{eq:loss_total}
\end{equation}
where $\lambda_{\textup{m}},\lambda_{\textup{p}},\lambda_{\textup{j}},\lambda_{\textup{KL}}$ are respectively the scalings of the loss terms.
The reconstruction of human pose is realized at three levels: 1) 3D mesh $\mathbf{V}\in\mathbb{R}^{V\times3}$, 3D keypoints $\mathbf{y}\in\mathbb{R}^{J\times3}$, and joint poses represented as rotation matrices $\mathbf{R}\in\mathrm{SO}(3)\in\mathbb{R}^{J\times3}$, computed as:
\begin{equation}
    \begin{split}
        & \mathcal{L}_{\textup{mesh}} = \frac{1}{V}\sum_{v=1}^V |\mathbf{V}_v-\hat{\mathbf{V}}_v|,\quad \mathcal{L}_{\textup{kps}} = \frac{1}{J}\sum_{j=1}^{J} |\mathbf{y}_j - \hat{\mathbf{y}}_j|~, \\
        & \mathcal{L}_{\textup{pose}} = \frac{1}{J}\sum_{j=1}^J \arccos \left(\frac{\mathrm{tr}(\mathbf{R}_j^\top \hat{\mathbf{R}}_j)-1}{2}\right)~.
    \end{split}
\end{equation}
We maximize the ELBO by minimizing the log-likelihood.
The KL divergence loss between the uni-modal VAE latent and the multi-modal MoG prior is computed as:
\begin{equation}
    \mathcal{L}_{\mathrm{KL}} = \log \mathcal{N}(\mathbf{z}|\mu,\sigma^2) - \log \sum_{k=1}^{K} w_k \mathcal{N}(\mathbf{z}|\mu_k,\sigma_k^2)~,
\end{equation}
where $\mu,\sigma^2$ are the outputs of the VAE encoder, and the latent $\mathbf{z} = \mu + \sigma\cdot\mathcal{N}(0,\mathbf{I})$, known as the reparameterization trick for differentiable optimization.

\subsection{Fitting SMPL mesh to 2D poses}
\label{subsec:fitting}

The task of recovering 3D mesh from either detected or ground-truth (GT) 2D joints is inherently ill-posed, \ie multiple 3D mesh solutions can satisfy one 2D observation.
This motivates the development of the human prior over valid body poses, consisting of two main categories: 1) pose-space priors such as NRDF~\cite{he_cvpr24_nrdf} or DPoser~\cite{lu_iccv25_dposerx} that maps randomly sampled 3D poses to valid poses; and 2) latent-space priors with methods like GAN-S~\cite{davydov_cvpr22_gans} or VPoser~\cite{pavlakos_cvpr19_smplx} that predicts 3D body poses from a compact $32$-dimension latent vector.
Our method falls into the second category, with the latent vector learned to be from a MoG prior, instead of the over-smoothed uni-modal standard Gaussian.

To recover the 3D mesh given 2D joints, we optimize five variables: 3D global translation $\tau$, global orientation $\Theta$ in axis-angle representation, the latent vector $\mathbf{z}$ controlling the body pose, the SMPL shape $\beta$, and the weak-perspective camera matrix.
The latent vector is initially sampled from the learned MoG prior $\mathbf{z}\sim p_{\textup{MoG}}$, the global orientation is initialized at zero rotation, and the global translation and shape are initialized at zeros.
The total optimization objective is formulated as:
\begin{equation}
    \min_{\tau,\Theta,\mathbf{z},\beta,\Pi} E_{\mathrm{2D}} + \lambda_{\mathrm{\beta}}E_{\textup{shape}} + \lambda_{\mathrm{reg}}E_{\textup{reg}}~,
    \label{eq:optim}
\end{equation}
where $\lambda_{\mathrm{\beta}}, \lambda_{\mathrm{reg}}$ are respectively the weights of the shape and prior regularization terms.
The optimizing mesh is first projected by a joint regressor matrix $\mathbf{M}\in\mathbb{R}^{J\times V}$ from~\cite{loper_acm15_smpl} to obtain the 3D keypoint $\mathbf{J}_\mathrm{3D}\in\mathbb{R}^{J\times3}$. 
Then these 3D keypoints are projected to 2D keypoints $\mathbf{J}_\mathrm{2D}$ using the camera weak-perspective projection $\Pi: \mathbb{R}^{J\times3}\rightarrow\mathbb{R}^{J\times2}$:
\begin{equation}
    \begin{split}
        & \mathbf{V} = \textup{SMPL Layer} \left( p_{\psi}(\theta|\mathbf{z}\sim p_{\textup{MoG}}) \right)~,\\
        & \mathbf{J}_\mathrm{3D} = \mathbf{M}\,\mathbf{V}~, \quad \mathbf{J}_\mathrm{2D} = \Pi\left(\mathbf{J}_\mathrm{3D}\right) = \,\mathbf{J}_\mathrm{3D}
        \begin{bmatrix}
            s_x & 0 \\
            0 & s_y \\
            0 & 0 \\
        \end{bmatrix}
        +
        \begin{bmatrix}
            t_x \\
            t_y
        \end{bmatrix}
        ~,\\
    \end{split}
    \label{eq:V_init}
\end{equation}
where scalars $s_x, s_y, t_x, t_y$ are optimizable scales and translations along $x$ and $y$ axes, respectively.
Given the target 2D pose $\tilde{\mathbf{J}}_\mathrm{2D}$, from either GT or HRNet predictions, the 2D optimization objectives are computed using the Huber loss with the threshold $\Delta=0.1$:
\begin{equation}
    E_{\mathrm{2D}} = \frac{1}{J}\sum_{j=1}^{J}
    \begin{cases}
        0.5(\mathbf{J}_\mathrm{2D} - \tilde{\mathbf{J}}_\mathrm{2D})^2, \quad \textup{if}~|\mathbf{J}_\mathrm{2D} - \tilde{\mathbf{J}}_\mathrm{2D}|<\Delta \\
        \Delta(|\mathbf{J}_\mathrm{2D} - \tilde{\mathbf{J}}_\mathrm{2D}| - 0.5\Delta),\quad \textup{if otherwise}.
    \end{cases}
\end{equation}
The choice of Huber loss is motivated by the ill-pose nature of 2D-3D recovery, and also to address the noisiness of HRNet monocular predictions.

During optimization, especially when encountering complex out-of-distribution poses, the latent $\mathbf{z}$ could move away from the learned MoG prior and potentially produce implausible poses.
To constrain the latent $\mathbf{z}$ to be close to the learned MoG prior, we use the regularization loss $E_{\textup{reg}}$ that computes the negative log-likelihood (NLL):
\begin{equation}
    E_{\textup{reg}} = - \sum_{i=1}^{d} \log \left(\sum_{k=1}^{K} w_k \frac{1}{\sqrt{2\pi \sigma_k^2}} \exp\left( -\frac{(\mathbf{z}_i-\mu_k)^2}{2\sigma_k^2}\right) \right)
    \label{eq:nll}
\end{equation}
Due to the ill-posed setup, the mesh is free to deform by the shape parameter $\beta$, which might lead to highly implausible human shapes that still satisfy the 2D\&3D observations.
Therefore, we regulate $\beta$ via the loss $E_{\textup{shape}} = \sum_{b=1}^{10}(\textup{ReLU}(|\beta_b| - 0.5))^2$, with $0.5$ being the threshold where the human shape starts to deform unnaturally.

\subsection{Implementation details}
\label{subsec:implementation}

We train the VAE with a MoG prior for a total of $25$ epochs with an initial learning rate of $2e^{-3}$, a batch size of $1024$, and the AdamW optimizer.
The learning rate is scheduled using the \texttt{CosineAnnealingLR} over $25$ epochs.
The VAE architecture is inherited from VPoser~\cite{pavlakos_cvpr19_smplx}, with BatchNorm and LeakReLU activations between hidden layers.
In~\cref{eq:loss_total}, the scaling factors are $\lambda_{\textup{m}}=4,\lambda_{\textup{p}}=2,\lambda_{\textup{j}}=2,\lambda_{\textup{KL}}=5e^{-3}$, similar to~\cite{pavlakos_cvpr19_smplx} for a fair comparison.
The body orientation $\Theta$ and the body pose $\theta$ are represented in axis-angle format for optimization and converted to rotation matrices before passing to the SMPL Layer.
We train the MoG model on three random seeds $0,42,100$ and report the mean and standard deviation of the metrics.

%% file: sections/4_experiments.tex
\section{Experiments}
\label{sec:experiments}

\subsection{Datasets}
\label{subsec:dataset}

We train and evaluate the VAE with learnable MoG prior on the AMASS dataset~\cite{mahmood_iccv19_amass}, which is a large-scale collection of multiple motion capture databases, containing more than $11000$ motions collected from over $300$ human performers.
We learn to reconstruct the SMPL pose via the VAE, while restricting the latent vector to be of the MoG prior, using the same train/valid/test split as previous work~\cite{pavlakos_cvpr19_smplx,davydov_cvpr22_gans}.
The task of SMPL mesh fitting is conducted on the test split of Human3.6M, which consists of two human performer (S9 and S11) conducting $15$ difference actions~\cite{ionescu_pami_h36m}.
We test the fitting approaches on two main settings: 1) using ground-truth (GT) 2D poses as targets, and 2) using the 2D poses estimated from an off-the-shelf 2D pose estimator HRNet~\cite{sun_cvpr19_hrnet}.
HRNet predicts 2D joint heatmaps, and we use their \texttt{argmax} as the optimization target.
We also leverage the fine-tuned HRNet model on Human3.6M from~\cite{wehrbein_iccv21_nfs} for better 2D estimations.

\subsection{Evaluation metrics}
\label{subsec:metrics}

For comparisons with related work on human pose prior, we quantify the pose generations via multiple metrics that can be split into multiple categories.

\subsubsection{Sample quality}
Inspired by~\cite{davydov_cvpr22_gans}, we compute the Recall and Precision by first generating $100$K samples from each generator, then for each ground truth body mesh $\mathbf{V}_{\mathrm{GT}}$, we select the sampled mesh that minimizes L2 distance (in \unit{\milli\metre}).
The Recall is computed as the averaged $\delta(\mathbf{V}_{\mathrm{GT}},\mathbf{V})$ from $10$K random $\mathbf{V}_{\mathrm{GT}}$ across the training or testing set.
The Precision can be obtained similarly by finding the closest GT mesh for each generated mesh and collect the averaged distance over $100$K generations.

\subsubsection{Mode coverage}
We measure the Coverage\&Density scores that address the overestimation limitations of Recall\&Prevision~\cite{naeem_icml20_metrics}.
Density counts how many real-sample $k$-neighborhood contain a generated sample, whereas Coverage, bounded in $[0, 1]$, measures the fraction of real samples whose neighborhoods contain at least one generation.
Following~\cite{he_cvpr24_nrdf}, we also compute the Fr\'echet Inception Distance (FID) from the 3D-keypoint generations to GT distribution.
FID however assumes Gaussian distribution, which is not the case for human poses, making it less important than other metrics.

\subsubsection{3D positional errors}
To quantify the reconstruction error, we use: 1) the Per-Vertex Error (PVE) to measure the average L2 error between reconstructed to GT meshes, 2) the Mean Per-Joint Position Error (MPJPE) to measure the mean L2 error between the reconstructed to GT 3D-keypoint poses, and 3) the Procrusted-aligned MPJPE (MPJPE-PA) that computed the MPJPE on the reconstructed 3D poses pre-processed by a procrutes-alignment procedure.
The procrustes-alignment removes the relative translation, rotation, scaling; and solely focuses on the local discrepancies between the 3D predicted poses to the GTs, making MPJPE-PA also the preferred metrics for mesh fitting tasks~\cite{davydov_cvpr22_gans,he_cvpr24_nrdf}.
We additionally report the MPJPE-2D (in pixels) on the re-projected 2D poses for the mesh 2D fitting task.
In details, the PVE and MPJPE calculations are:
\begin{equation}
    \textup{PVE} = \frac{1}{V}\sum_{v=1}^V \Vert \mathbf{V}_\mathrm{GT} - \mathbf{V}\Vert_2~, \quad
    \textup{MPJPE} = \frac{1}{J}\sum_{j=1}^J \Vert \mathbf{J}_\mathrm{GT} - \mathbf{J}\Vert_2~.
\end{equation}

\subsection{Experimental results}
\label{subsec:exp_results}

\begin{table}[t]
    \centering
    \footnotesize
    \begin{tabularx}{\linewidth}{@{\extracolsep{\fill}}clccccc}
        \toprule
        Data & Method & Recall\textsuperscript{$\downarrow$} & Precision\textsuperscript{$\downarrow$} & Coverage\textsuperscript{$\uparrow$} & Density\textsuperscript{$\uparrow$} & FID\textsuperscript{$\downarrow$}~{\scriptsize$(\times10^{-2})$} \\
        \midrule
        \multirow{7}{*}{\rotatebox[origin=c]{90}{Train split}}
         & NRDF~\cite{he_cvpr24_nrdf}\textsuperscript{\dag} & $96.91\pm24.42$ & $135.27\pm63.20$ & $0.08\pm0.01$ & $0.26\pm0.06$ & $66.54\pm1.98$ \\
         & DPoser~\cite{lu_iccv25_dposerx}\textsuperscript{\dag} & $\underline{54.93}\pm25.29$ & $64.53\pm27.89$ & $0.73\pm0.02$ & $0.88\pm0.03$ & $2.51\pm0.35$ \\ 
        \cmidrule(){2-7}
         & GAN-N~\cite{davydov_cvpr22_gans} & $55.09\pm26.10$ & $63.26\pm28.84$ & $\underline{0.76}\pm0.02$ & $\underline{0.90}\pm0.03$ & $1.61\pm0.21$ \\
         & GAN-U~\cite{davydov_cvpr22_gans} & $55.28\pm26.54$ & $\underline{62.43}\pm27.39$ & $0.75\pm0.02$ & $0.89\pm0.04$ & $1.66\pm0.21$ \\
         & GAN-S~\cite{davydov_cvpr22_gans} & $55.27\pm26.08$ & $63.29\pm28.98$ & $\underline{0.76}\pm0.02$ & $0.86\pm0.05$ & $\underline{1.48}\pm0.24$ \\
         & VPoser~\cite{pavlakos_cvpr19_smplx} & $65.50\pm30.63$ & $66.95\pm24.02$ & $0.69\pm0.02$ & $0.80\pm0.05$ & $1.89\pm0.28$ \\
         & LMoG-Prior & $\mathbf{52.63}\pm26.33$ & $\mathbf{60.96}\pm28.90$ & $\mathbf{0.82}\pm0.02$ & $\mathbf{1.05}\pm0.05$ & $\mathbf{1.36}\pm0.30$ \\
        \midrule
        \multirow{7}{*}{\rotatebox[origin=c]{90}{Test split}}
         & NRDF~\cite{he_cvpr24_nrdf}\textsuperscript{\dag} & $96.85\pm24.98$ & $139.91\pm61.27$ & $0.08\pm0.01$ & $0.21\pm0.05$ & $59.83\pm1.65$ \\
         & DPoser~\cite{lu_iccv25_dposerx}\textsuperscript{\dag} & $\mathbf{61.57}\pm26.97$ & $\mathbf{69.00}\pm28.85$ & $\mathbf{0.59}\pm0.03$ & $\underline{0.72}\pm0.04$ & $4.34\pm0.51$ \\ 
        \cmidrule(){2-7}
         & GAN-N~\cite{davydov_cvpr22_gans} & $63.56\pm27.81$ & $70.17\pm29.34$ & $0.53\pm0.02$ & $0.62\pm0.04$ & $\mathbf{4.17}\pm0.31$ \\
         & GAN-U~\cite{davydov_cvpr22_gans} & $64.28\pm28.72$ & $69.53\pm28.14$ & $0.53\pm0.03$ & $0.62\pm0.04$ & $4.59\pm0.32$ \\
         & GAN-S~\cite{davydov_cvpr22_gans} & $63.95\pm27.55$ & $70.09\pm29.05$ & $0.52\pm0.03$ & $0.59\pm0.04$ & $\underline{4.27}\pm0.30$ \\
         & VPoser~\cite{pavlakos_cvpr19_smplx} & $74.38\pm34.31$ & $72.46\pm25.09$ & $0.51\pm0.03$ & $0.58\pm0.05$ & $6.13\pm0.38$ \\
         & LMoG-Prior & $\underline{62.09}\pm27.24$ & $\underline{69.29}\pm28.48$ & $\underline{0.57}\pm0.03$ & $\mathbf{0.73}\pm0.05$ & $5.71\pm0.60$ \\
        \bottomrule    
    \end{tabularx}
    \caption{Generative evaluation on the train and test splits of the AMASS dataset~\cite{mahmood_iccv19_amass}.
    \textsuperscript{\dag} Models evaluated with published checkpoints.
    We report the average performance across 10 independent runs (mean $\pm$ std) and denote the \textbf{best} and the \underline{second best} results in respective metrics.
    \vspace{-10pt}
    }
    \label{tab:amass_comparison}
\end{table}

\begin{figure}[t!]
    \centering
    \begin{minipage}[t]{0.32\textwidth}
        \centering
        \includegraphics[width=\linewidth]{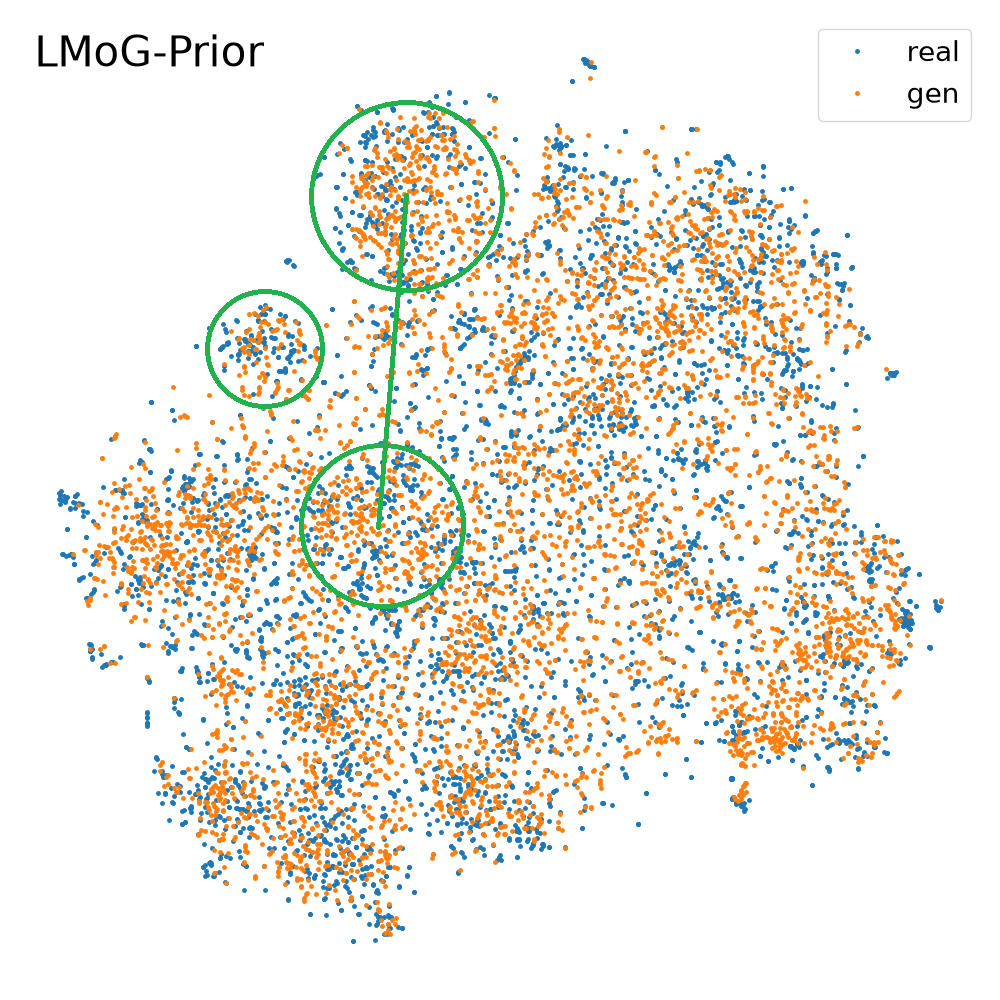}
    \end{minipage}%
    ~ 
    \begin{minipage}[t]{0.32\textwidth}
        \centering
        \includegraphics[width=\linewidth]{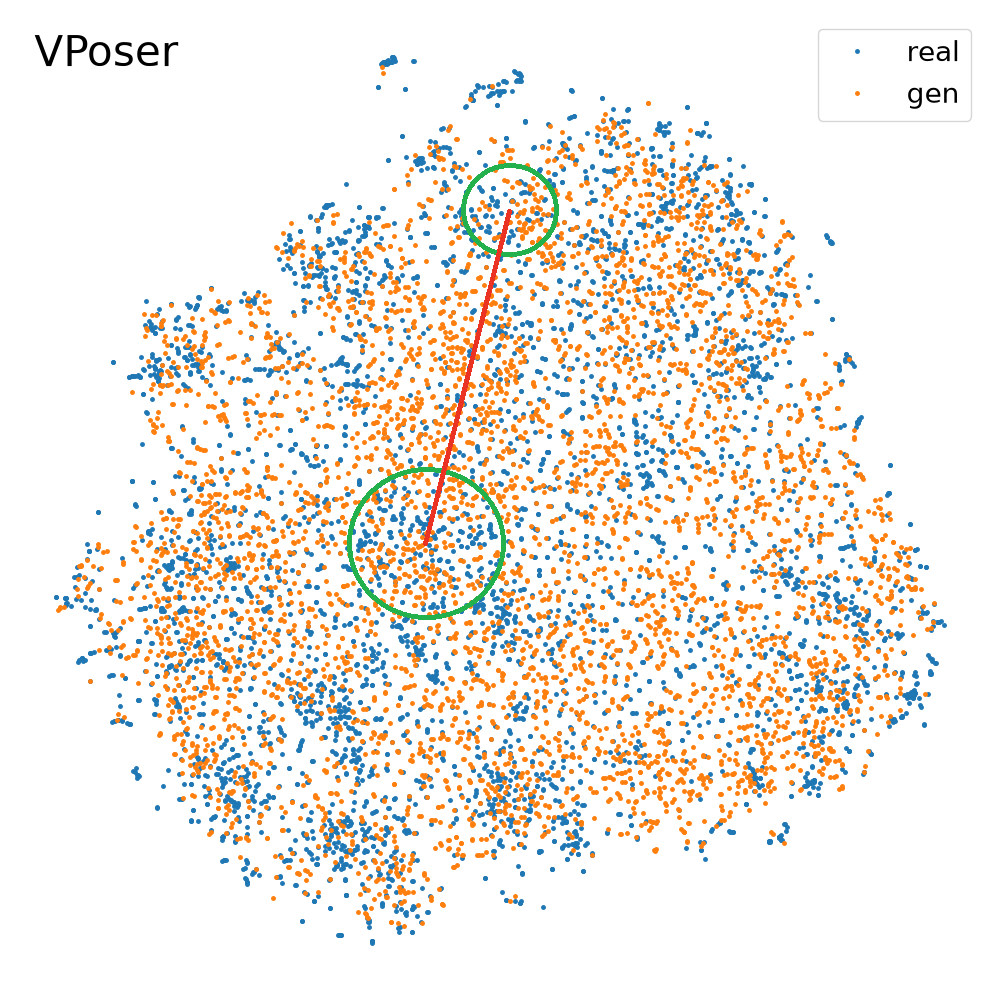}
    \end{minipage}
    ~ 
    \begin{minipage}[t]{0.32\textwidth}
        \centering
        \includegraphics[width=\linewidth]{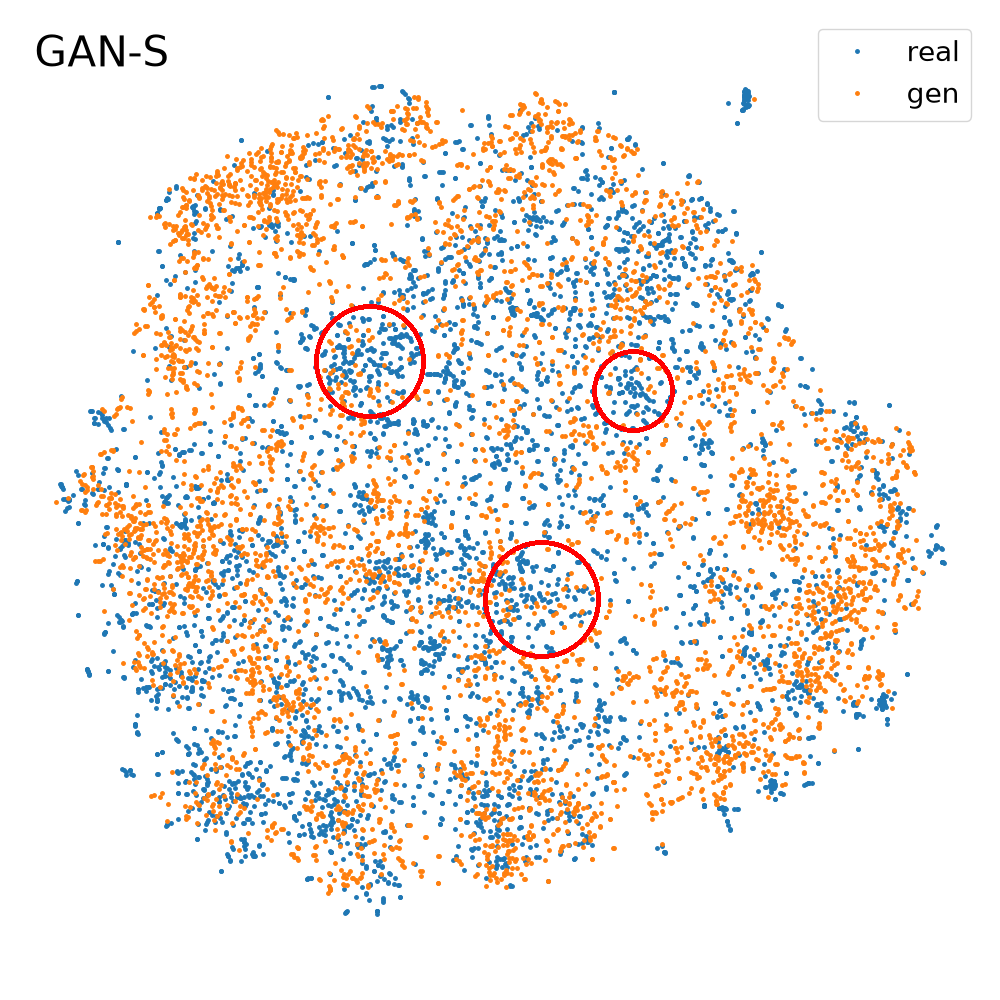}
    \end{minipage}
    \caption{
    The t-SNE plots of different pose priors: LMoG-Prior~(ours), VPoser~\cite{pavlakos_cvpr19_smplx}, GAN-S~\cite{davydov_cvpr22_gans}.
    Blue: real poses, and orange: generated poses.
    Green/red circles show good/poor mode coverage.
    Green/red lines show low/high in-between-mode samples (smoothing problem).
    }
    \label{fig:tsne}
\end{figure}

\subsubsection{Generation quality}

In~\cref{tab:amass_comparison}, we present the comparisons of our method, named LMoG-Prior, to related work on the train\&test splits of AMASS dataset following~\cite{davydov_cvpr22_gans}.
Our LMoG-Prior records a significant improvements over the baseline VPoser~\cite{pavlakos_cvpr19_smplx}.
On AMASS train split LMoG-Prior achieves better result with $19.64\%$ in Recall, $8.95\%$ in Precision, $18.84\%$ in Coverage, $31.25\%$ in Density, and $28.04\%$ in FID.
Whereas, on AMASS test split, $16.52\%$ in Recall, $4.37\%$ in Precision, $7.84\%$ in Coverage, $11.76\%$ in Density, and $6.85\%$ in FID.
The GAN-based methods~\cite{davydov_cvpr22_gans} also address the over-smoothing effect of the Gaussian prior via adversarial training, which explain their better results than VPoser across all three prior-variants: GAN-N (normal), GAN-U (uniform), GAN-S (spherical).
By learning the MoG prior, we address the limitation of VPoser, and achieve better results than GAN models on all generative metrics, except the FID on the test split.
Essentially, LMoG-Prior is better at mode coverage and more diverse pose generation, \ie higher Diversity scores, while GAN is better at generating realistic poses with lower coverage.
More recent work such as NRDF~\cite{he_cvpr24_nrdf} or DPoser~\cite{lu_iccv25_dposerx} do not belong to the same category of latent-based pose generation, thus are not directly comparable.
DPoser with the SOTA diffusion model achieves the best overall results on the AMASS test split.
However, our LMoG-Prior with the simple VAE model came very close with second best results and even the best in Density score on the test split, while showing clear advantages over DPoser on the train split.
We present the t-SNE plots of our LMoG-Prior with $K=14$ components, VPoser, and GAN-S in~\cref{fig:tsne}.
VPoser tends to cover all modes at the cost of generating many blurry or in-between-mode samples.
Meanwhile, GAN-S commits to a few well-performing modes and dropping the remaining ones.
Conversely, LMoG-Prior covers all modes without the cost of in-between samples (\ie clear cluster boundary), while not suffering from mode dropping.

\begin{table}[t]
    \centering
    \begin{tabularx}{\linewidth}{@{\extracolsep{\fill}}lcccccc}
        \toprule
        \multirow{2}{*}{Method} & \multicolumn{3}{c}{Fitting to HRNet's 2D poses~\cite{sun_cvpr19_hrnet}} & \multicolumn{3}{c}{Fitting to GT 2D poses} \\
         & MPJPE-PA\textsuperscript{$\downarrow$} & MPJPE\textsuperscript{$\downarrow$} & MPJPE-2D\textsuperscript{$\downarrow$} & MPJPE-PA\textsuperscript{$\downarrow$} & MPJPE\textsuperscript{$\downarrow$} & MPJPE-2D\textsuperscript{$\downarrow$} \\
        \midrule
        Naive & $194.0$ & $273.4$ & $22.4$ & $173.9$ & $243.2$ & $18.1$ \\
        GAN-N~\cite{davydov_cvpr22_gans} & $100.4$ & $174.5$ & $12.6$ & $94.8$ & $159.2$ & $10.5$ \\
        GAN-U~\cite{davydov_cvpr22_gans} & $113.0$ & $187.8$ & $13.4$ & $108.3$ & $170.4$ & $11.1$ \\
        GAN-S~\cite{davydov_cvpr22_gans} & $103.6$ & $\underline{163.6}$ & $12.4$ & $98.1$ & $\mathbf{148.8}$ & $10.3$ \\
        VPoser~\cite{pavlakos_cvpr19_smplx} & $\underline{101.7}$ & $169.6$ & $\underline{11.7}$ & $94.8$ & $152.5$ & $\mathbf{9.1}$ \\
        LMoG-Prior & $\mathbf{84.5}$ & $\mathbf{149.7}$ & $\mathbf{11.3}$ & $\mathbf{83.2}$ & $\underline{152.1}$ & $\underline{9.8}$ \\
        \bottomrule
    \end{tabularx}
    \caption{
    The results of mesh fitting to 2D poses using different body pose priors.
    The naive method optimizes the body pose $\theta$ directly, while prior-based methods optimize the compact latent vector $\mathbf{z}$ and decode back to pose $\theta$.
    For fair comparisons, all optimizing variables are initialized at zeros, and all methods use the same loss scalings, optimization steps and learning rate.
    }
    \label{tab:results_2d}
\end{table}

\subsubsection{Mesh fitting to 2D poses}

\begin{figure}[t]
    \centering
    \begin{minipage}[t]{0.31\textwidth}
        \centering
        \includegraphics[width=\linewidth]{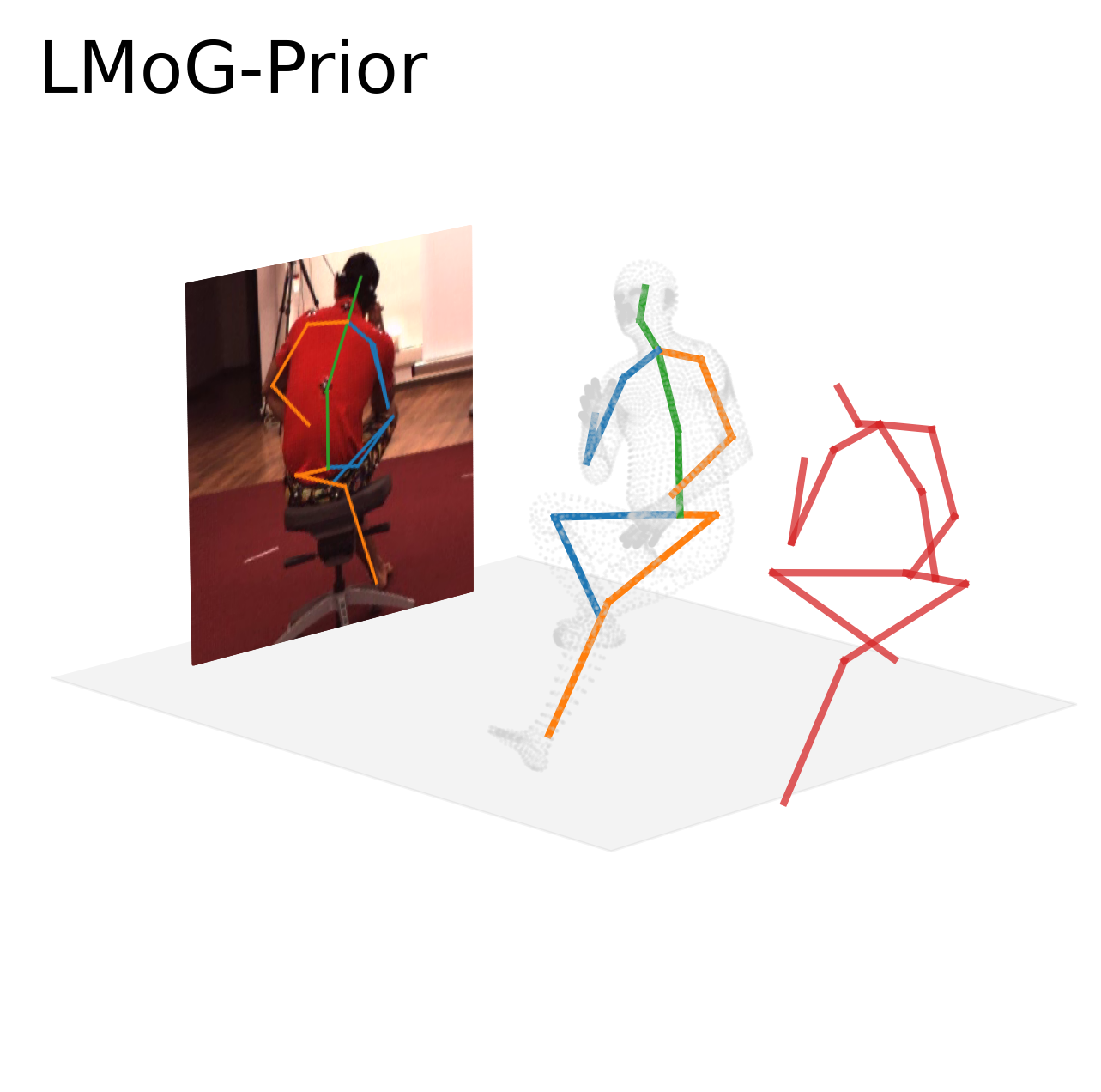}
    \end{minipage}%
    ~ 
    \begin{minipage}[t]{0.31\textwidth}
        \centering
        \includegraphics[width=\linewidth]{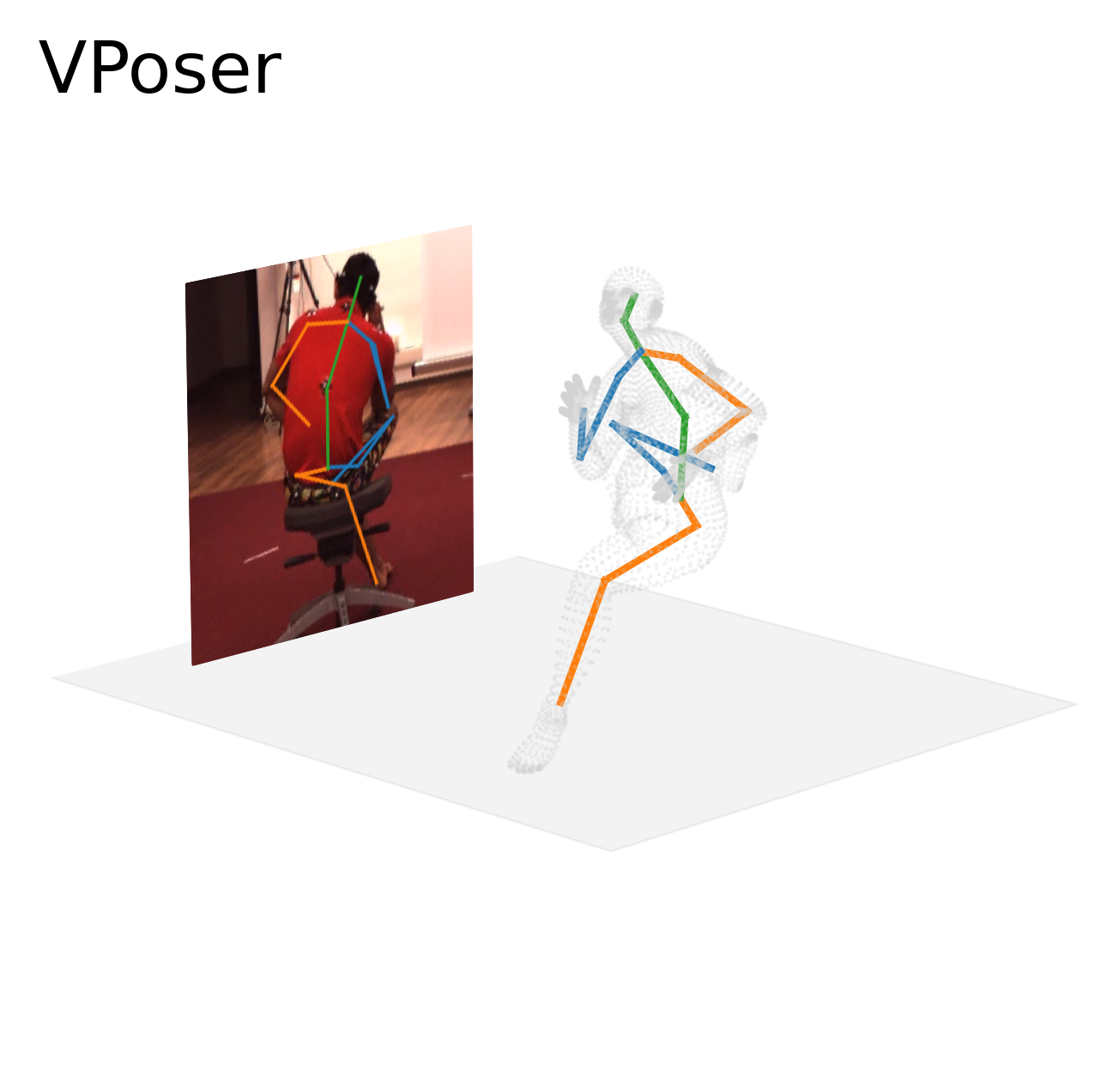}
    \end{minipage}
    ~ 
    \begin{minipage}[t]{0.31\textwidth}
        \centering
        \includegraphics[width=\linewidth]{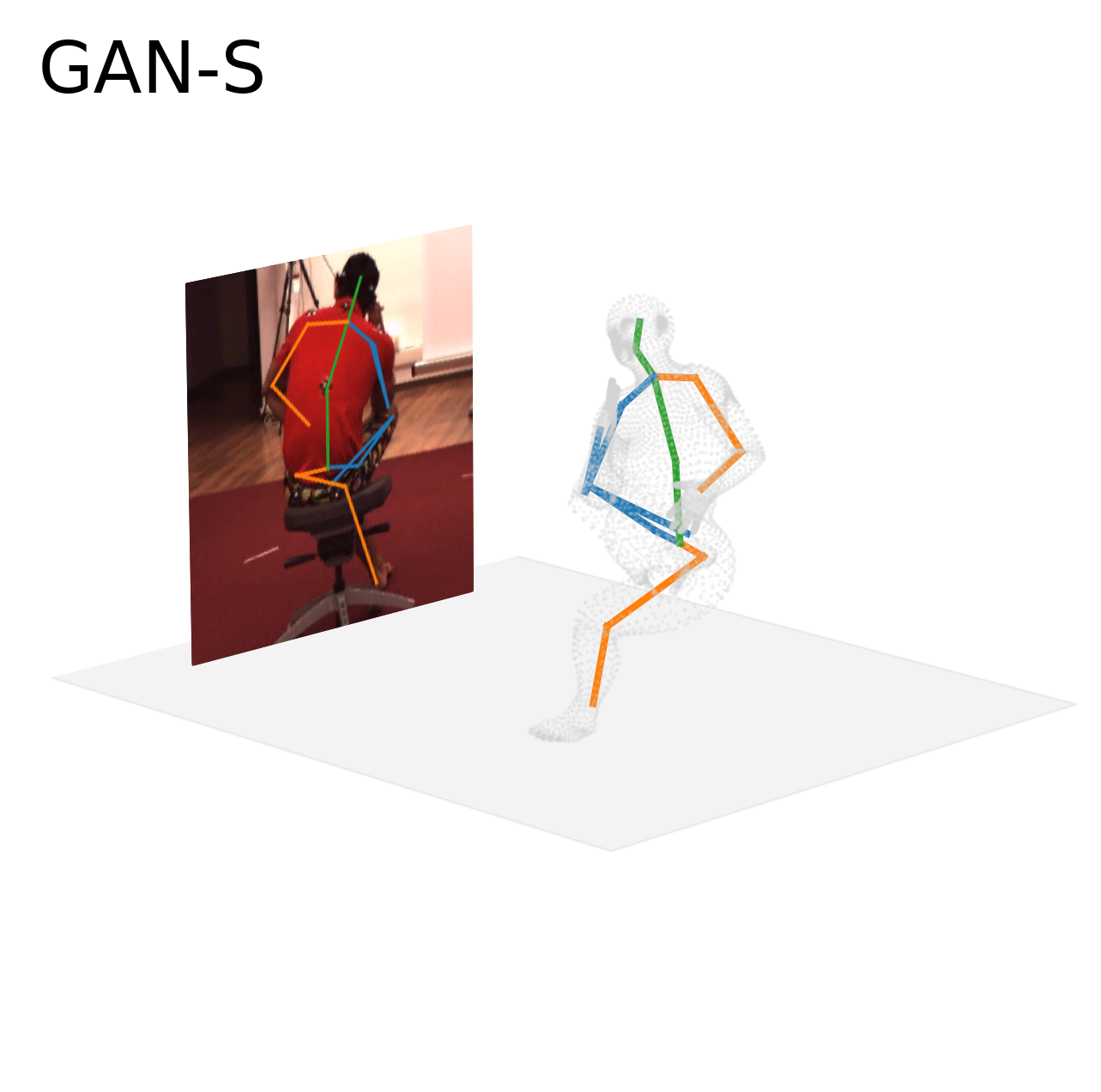}
    \end{minipage}
    \caption{
    A challenging case of Human3.6M, with SMPL mesh fitting to a HRNet 2D pose.
    The 3D view is rotated $180^\circ$ from the camera view to observe the occluded legs.
    The SMPL mesh is overlayed in grey on the estimated 3D poses.
    Blue denotes right side, orange left, and green middle of the human pose.
    The GT 3D pose (left) is shown in red.
    }
    \label{fig:qual_h36m}
\end{figure}

We present the quantitative results on the test split of the Human3.6M~\cite{ionescu_pami_h36m} of mesh fitting to 2D poses from both HRNet and GT on~\cref{tab:results_2d}.
For all models, we optimize the SMPL parameters using Adam with a batch size of $2048$, learning rate $0.02$ and CosineAnnealing scheduler for $2500$ steps.
The proposed show clear benefits when fitting the SMPL mesh to the noisy HRNet 2D poses, with the improvement of MPJPE-PA by $15.8\%$, MPJPE by $8.4\%$, MPJPE-2D by $3.4\%$ compared to the respective closest methods.
When using the GT 2D poses as targets, LMoG-Prior still demonstrates the high 3D pose reconstruction accuracy, with the best MPJPE-PA of $83.2\unit{\milli\metre}$, and the second best MPJPE of $152.1\unit{\milli\metre}$ and MPJPE-2D of $9.8$ pixels.
The fitting 3D SMPL mesh to 2D poses is ill-posed, \ie many 3D poses constitute one 2D pose, which explains the close MPJPE-2D scores between different methods.
Furthermore, our LMoG-Prior prior's results are not prone to the choice of 2D poses, demonstrated by the lower result differences between using HRNet's and GT 2D poses.
We present an example of challenging pose with occlusions in~\cref{fig:qual_h36m}, where the LMoG-Prior helps the optimization finding a better 3D pose than VPoser and GAN-S.

\subsection{Ablation study}

The ablation study of different numbers of components for the MoG prior are presented in~\cref{tab:ablation}.
We start from $K=5$ components and gradually add $3$ components at each training.
The reconstruction errors at $K=17$ are best, with an PVE of $32.4\unit{\milli\metre}$, MPJPE-PA of $23.3\unit{\milli\metre}$, and MPJPE of $28.3\unit{\milli\metre}$, with a trade-off in generative Coverage and Density measurements.
The $K=14$ variant has the best trade-off between reconstruction errors and generative performance.
The number of parameters scaled linearly with the number of MoG components, \ie $\textup{params.} = 2K(32)+K$, where the mean and variance vectors of each component has a dimension of $32$.
Despite the difference in their number of parameter, the processing time to generate $10$K SMPL poses is consistently at $0.13\unit{\second}$, introducing no computational overhead compared to the baseline uni-modal VPoser.

\begin{table}[t]
    \centering
    \begin{tabularx}{\linewidth}{@{\extracolsep{\fill}}lccccccr}
        \toprule
        Method & $K$ & PVE\textsuperscript{$\downarrow$} & MPJPE-PA\textsuperscript{$\downarrow$} & MPJPE\textsuperscript{$\downarrow$} & Coverage\textsuperscript{$\uparrow$} & Density\textsuperscript{$\uparrow$} & Params. / T \\
        \midrule
        VPoser~\cite{pavlakos_cvpr19_smplx} & $1$ & $33.2$ & $24.1$ & $28.6$ & $0.51$ & $0.58$ & $64$ / $0.13\unit{\second}$ \\
        LMoG-Prior & $5$ & $33.0\pm0.2$ & $23.8\pm0.1$ & $28.3\pm0.1$ & $0.56\pm0.03$ & $0.70\pm0.06$ & $325$ / $0.13\unit{\second}$ \\
        LMoG-Prior & $8$ & $33.0\pm0.1$ & $23.7\pm0.1$ & $28.3\pm0.1$ & $0.53\pm0.03$ & $0.72\pm0.05$ & $520$ / $0.13\unit{\second}$ \\
        LMoG-Prior & $11$ & $32.7\pm0.2$ & $\underline{23.5}\pm0.2$ & $28.0\pm0.2$ & $0.56\pm0.02$ & $0.71\pm0.06$ & $715$ / $0.13\unit{\second}$ \\
        LMoG-Prior & $14$ & $\underline{32.7}\pm0.1$ & $23.6\pm0.2$ & $\underline{28.0}\pm0.1$ & $\mathbf{0.57}\pm0.03$ & $\mathbf{0.73}\pm0.05$ & $910$ / $0.13\unit{\second}$ \\
        LMoG-Prior & $17$ & $\mathbf{32.4}\pm0.1$ & $\mathbf{23.3}\pm0.2$ & $\mathbf{27.7}\pm0.1$ & $0.56\pm0.03$ & $0.70\pm0.06$ & $1105$ / $0.13\unit{\second}$ \\
        LMoG-Prior & $20$ & $32.9\pm0.1$ & $23.8\pm0.1$ & $28.3\pm0.1$ & $\mathbf{0.57}\pm0.02$ & $\mathbf{0.73}\pm0.05$ & $1300$ / $0.13\unit{\second}$ \\
        \bottomrule
    \end{tabularx}
    \caption{
    The ablation study on MoG components.
    The positional errors (PVE, MPJPE-PA, MPJPE) are averaged over $3$ random seeds.
    The coverage and density are computed from 10K generated and 10K real poses, repeating 10 times.
    Params: the number of parameters of $K$ components.
    T: the time (in \unit{\second}) to generate 10K samples on a NVIDIA A100.
    }
    \label{tab:ablation}
\end{table}

%% file: sections/5_conclusion.tex
\section{Conclusion}
\label{sec:conclusion}

In this paper, we address the captures of human pose prior, using learnable Mixtures of Gaussian to better capture the complexity of the valid human pose distribution.
The proposed method, LMoG-Prior, addresses the over-smoothing of the uni-modal standard Gaussian prior on human pose distribution, while showing preventing the issue of mode collapses as in GAN.
Towards the downstream task of 2D mesh fitting, optimizing with LMoG-Prior show advantages in both quantitative and qualitative results, especially when using the HRNet's 2D poses.
Future work can investigate the correspondences between the learned MoG components to semantic action classes, leading to a better interpretation of the prior and potential benefiting downstream uses.